%% file: main.tex
\documentclass{article}
\usepackage{microtype}
\usepackage{graphicx}
\usepackage[table]{xcolor}
\usepackage[hyphens]{url}
\usepackage[hyperfootnotes=false]{hyperref}
\usepackage[preprint]{icml2027}
\hypersetup{pdfsubject={Preprint in ICML 2027 format}}
\usepackage{amsfonts,amssymb,amsmath,bm}
\usepackage{multirow,makecell}
\usepackage{arydshln}
\usepackage{booktabs}
\expandafter\let\csname endtabular*\endcsname\endtabular
\newcommand*\rot{\rotatebox{60}}
\usepackage{enumitem}
\icmltitlerunning{Street to Earth: Image Geo-localization with Earth Embedding Fields}
\icmlkeywords{Image geo-localization, Earth embeddings, cross-modal retrieval}

\begin{document}
\twocolumn[
\icmltitle{\texorpdfstring{Street to Earth: Image Geo-localization with Earth Embedding Fields}{Street to Earth: Image Geo-localization with Earth Embedding Fields}}
\begin{icmlauthorlist}
\icmlauthor{Zichao Zeng}{ucl}
\icmlauthor{Junyuan Liu}{ucl}
\icmlauthor{Xinglei Wang}{ucl}
\icmlauthor{Yitai Cheng}{ucl} \\
\icmlauthor{Konstantin Klemmer}{ucl}
\icmlauthor{Tao Cheng}{ucl}
\icmlauthor{James Haworth}{ucl}
\icmlauthor{Jan Boehm}{ucl}
\end{icmlauthorlist}
\icmlaffiliation{ucl}{University College London, London, United Kingdom}
\icmlcorrespondingauthor{Zichao Zeng}{zichao.zeng.21@ucl.ac.uk}
\icmlcorrespondingauthor{Xinglei Wang}{xinglei.wang@ucl.ac.uk}

\vskip 0.3in
]
\printAffiliationsAndNotice{}

\begin{abstract}
Image geo-localization is commonly formulated as retrieval against geo-referenced ground-level images, aerial imagery, or rendered maps. However, such reference galleries can be costly to collect, store, update, and scale to dense geographic coverage. Recent Earth observation foundation models offer a simpler reference source: broadly available satellite observations are transformed into location-indexed, compact, precomputed embedding fields which are easy to update and rich in natural and built-environment semantics. We formulate \textbf{\underline{S}treet-view \underline{to} \underline{E}arth-embedding \underline{G}eo-\underline{L}ocalization (S2EGL)}, a task setting that localizes street-view images against dense Earth embedding fields. To support systematic evaluation, we align multi-city street-view data with several Earth embedding sources and design approaches for both labeled-gallery retrieval and dense city-scale search. We further benchmark combinations of visual foundation models and Earth embeddings under a unified cross-representation alignment framework. 
As a lightweight spatial baseline for this setting, we introduce \textbf{\underline{S}patial \underline{E}arth-\underline{E}mbedding \underline{K}ernel (SEEK)}, which aggregates center and neighboring Earth embeddings with shared kernel weights to address local spatial mismatch.
Within-city experiments across multiple visual encoders and Earth embedding models establish S2EGL baselines and show consistent retrieval gains from local Earth embedding structure. Compared with higher-dimensional reference descriptors, low-dimensional Earth descriptors reduce storage by up to
132 times and speed up exact search by up to 66 times.
Code and data: \url{https://zichaozeng.github.io/S2EGL}.
\end{abstract}

\section{Introduction}
Image geo-localization is a core problem in computer vision and geospatial AI, with applications in urban perception, autonomous driving, and digital twins~\cite{VPR_Survey,GeoCLIP}. Given a ground-level image captured at an unknown location, the goal is to infer its geographic position by matching it against geo-referenced data. Existing approaches differ in reference representation, geographic coverage, storage cost, and scalability.

Some methods directly learn associations between visual observations and geographic coordinates or location embeddings, enabling location prediction without explicitly retrieving a reference image~\cite{ISNs,Pigeon,GeoCLIP,Planet}. However, such coordinate-supervised formulations typically encode geographic knowledge implicitly in model parameters and do not provide an explicit, spatially structured reference field that can be densely searched or readily updated. Retrieval-based methods, by contrast, predominantly formulate localization as matching a ground-level query against a geo-referenced gallery of ground-level or nadir images.

\begin{figure}[t]
\centering
\includegraphics[width=\columnwidth]{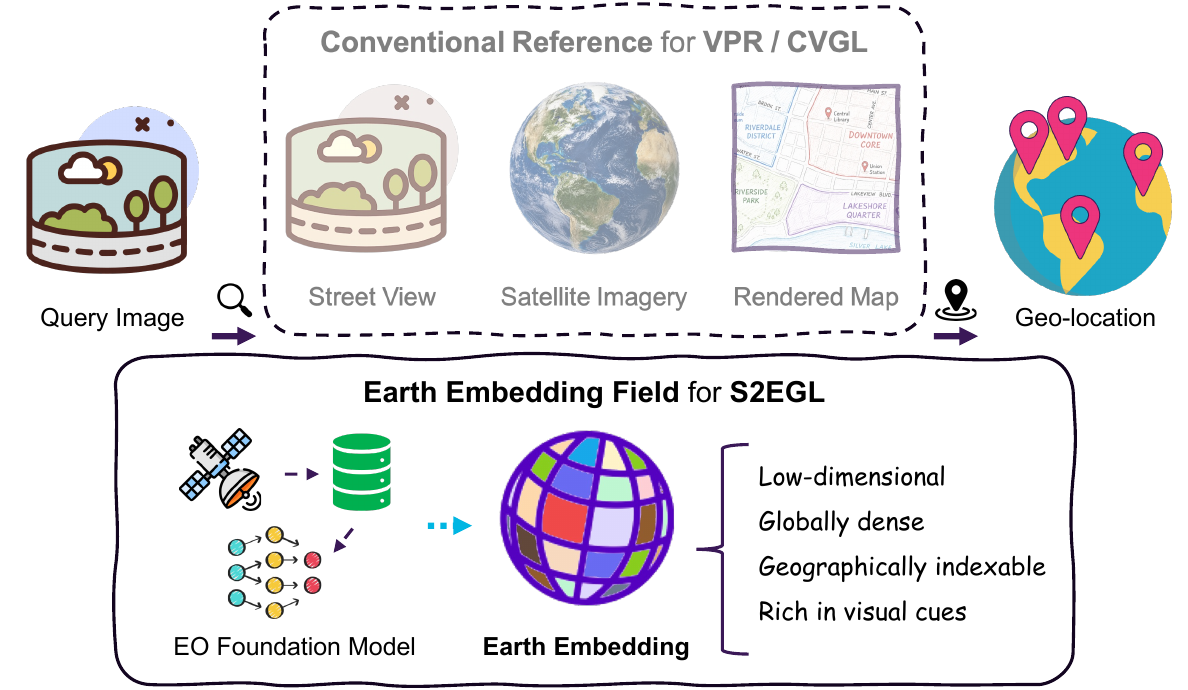} 
\caption{\textbf{Comparison of reference representations for image geo-localization.} Conventional VPR and CVGL retrieve from raw imagery or maps, whereas S2EGL searches a dense, geographically indexed Earth embedding field.}
\label{fig1}
\end{figure}

Visual Place Recognition (VPR) typically retrieves a query from a pre-collected database of ground-level images~\cite{VPR_Survey}. Because query and reference images often share similar viewpoints, VPR can achieve strong performance when dense and up-to-date reference coverage is available. This requirement, however, ties the reference gallery to the availability and maintenance of large street-view collections, which may be proprietary, unevenly distributed, or costly to acquire and update~\cite{GSV-cities,MSLS}. Cross-View Geo-Localization (CVGL) reduces the reliance on ground-level reference imagery by matching street views to overhead imagery or rendered maps~\cite{GSV-OSM,G-to-AGL,CNNCVGL}. These modalities provide broader spatial coverage and useful structural cues, including road layouts, building configurations, and urban morphology, but they also rely on their own data sources and preprocessing pipelines. High-resolution aerial imagery may be limited by ownership, geographic availability, and licensing restrictions, while rendered maps depend on vector data availability, tile generation, style choices, and synchronization with evolving databases~\cite{CVACT,CVUSA}. More generally, image-based reference galleries may require substantial preprocessing and storage, as well as dedicated reference-side visual encoders.

Many standard VPR and CVGL benchmarks additionally evaluate models using paired or sparsely sampled galleries, in which each query is associated with one or a few ground-level or overhead references~\cite{CVACT,CVUSA,MSLS,GSV-cities}. This setting differs from practical city-scale localization, where a model must search over a dense and spatially continuous candidate space. This motivates compact references that support dense geographic coverage and efficient retrieval.

Recent Earth observation (EO) foundation models turn broadly available, georeferenced satellite observations into dense Earth embeddings indexed by geographic location~\cite{EarthEmbeddingIntro}. Learned from large-scale EO data, these embeddings form spatially structured representations of the Earth’s surface, with each location associated with a compact feature vector~\cite{Tessera,Tesserav2,Alphaearth}. They encode a wide range of natural and built-environment characteristics, including land cover, vegetation, water bodies, infrastructure, built-up patterns, and urban morphology--altogether providing a ``fingerprint'' of a given location.
Their low dimensionality substantially reduces descriptor storage and search time, making it possible to search much denser reference galleries with the same computational resources.
We therefore study whether Earth embeddings derived from geographically indexed and regularly updated satellite observations can serve as compact references for dense geospatial retrieval.

We introduce \textbf{S}treet-view \textbf{to} \textbf{E}arth-embedding \textbf{G}eo-Localization (\textbf{S2EGL}), a novel geo-localization approach that retrieves street-view locations by matching image encodings against dense Earth embedding fields (Figure~\ref{fig1}). Unlike conventional VPR and CVGL, which searches galleries of geo-referenced images, S2EGL searches over geospatial features precomputed by EO foundation models. It therefore requires aligning ground-level visual observations with heterogeneous Earth representations and unlocks retrieval over dense multi-city candidate spaces. To facilitate systematic study, we align multi-city street-view data with several Earth embedding fields and evaluate visual foundation models in a unified alignment framework. 

A central challenge in S2EGL is that a street-view image observes a spatially extended environment, while its GNSS-derived Earth-cell assignment is pointwise and may be noisy. This creates a structural mismatch between the query observation and exact-cell supervision. To study whether local Earth context helps under this mismatch, we include \textbf{S}patial \textbf{E}arth-\textbf{E}mbedding \textbf{K}ernel (\textbf{SEEK}) as a lightweight spatial-aggregation baseline that preserves the dense vector-search interface. We evaluate SEEK for S2EGL on our \textbf{S}treet-view--\textbf{E}arth \textbf{E}mbedding (\textbf{SEE}) dataset under both labeled-gallery retrieval and dense city-scale search across multiple cities, visual encoders, and Earth embedding models. Our main contributions are summarized as follows:
\begin{itemize}[itemsep=0pt, topsep=0pt, nosep]
    \item We formulate \textbf{S2EGL}, a geo-localization task setting that matches street-view images against dense Earth embedding fields, providing a compact and precomputed alternative to conventional image-based reference galleries with lower descriptor storage and search costs.
    \item Based on \textbf{SEE}, we build a unified benchmark spanning multi-city street-view images and Earth embedding sources across multiple cities and provide complementary protocols for labeled-gallery retrieval and dense city-scale search.
    \item We establish pointwise cross-representation baselines and systematically study combinations of visual foundation models and Earth embedding models, revealing the capabilities and limitations of current Earth embeddings for image geo-localization.
    \item Beyond pointwise matching, we introduce \textbf{SEEK}, a lightweight spatial aggregation baseline whose learned shared kernel weights aggregate a center-surround basis, enabling the model to exploit local spatial structure.
\end{itemize}

\section{Related Work}
\input{sections/related_work}

\begin{figure*}[t]
  \centering

  \begin{minipage}[t]{0.45\textwidth}
    \centering
    \includegraphics[width=\linewidth]{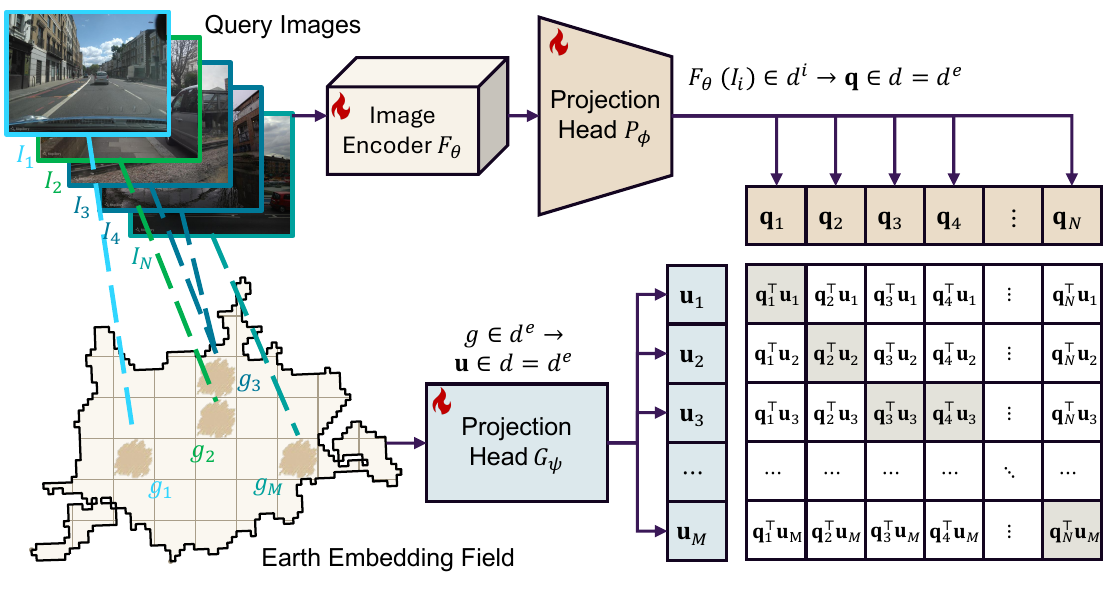}

    \small \textbf{(a)} Cross-Representation Alignment
  \end{minipage}
  \hspace{0.01\textwidth}
  \begin{minipage}[t]{0.53\textwidth}
    \centering
    \includegraphics[width=\linewidth]{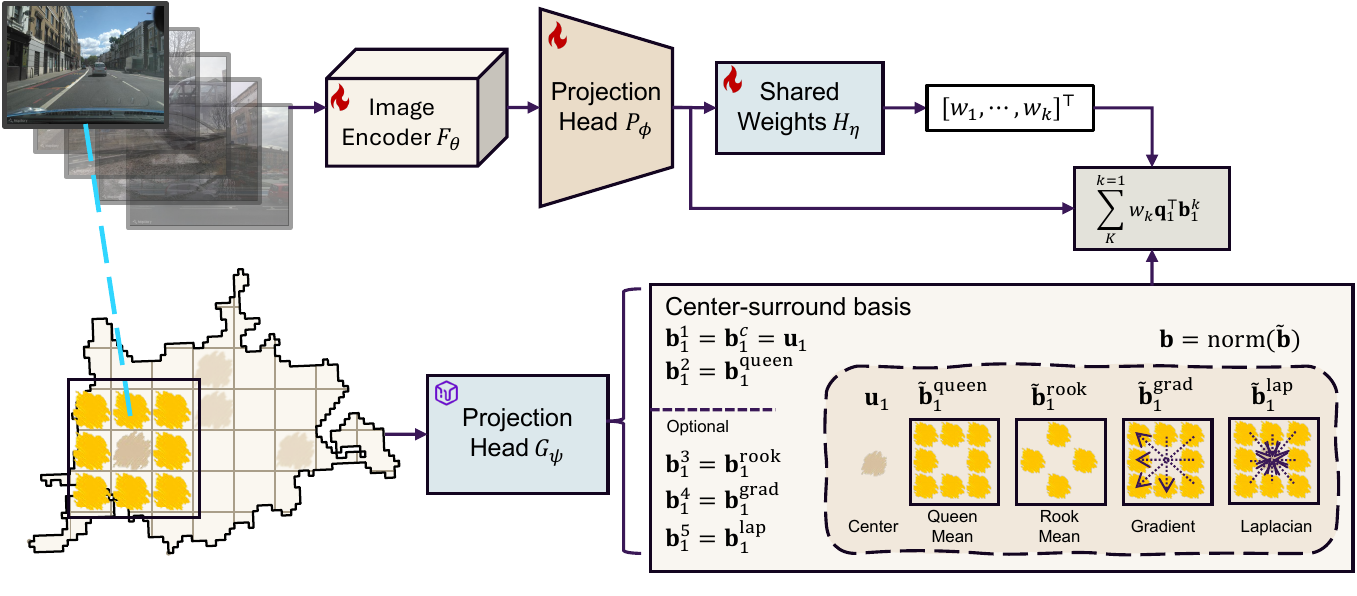}

    \small \textbf{(b)} SEEK
  \end{minipage}

  \caption{
  \textbf{Overview of the proposed S2EGL framework.} (a) Pointwise cross-representation alignment maps street-view queries and Earth embeddings into a shared retrieval space. (b) SEEK constructs a center-surround Earth basis and uses shared spatial aggregation weights to form precomputable reference descriptors.
  }
  \label{fig:framework}
\end{figure*}

\input{sections/method}
\input{sections/benchmark}
\input{sections/experiments}
\input{sections/discussion}
\bibliographystyle{icml2027}
\bibliography{main}
\end{document}

%% file: sections/related_work.tex
\paragraph{Image Geo-localization.} Existing approaches differ in how they represent candidate locations. Direct methods learn associations between images and geographic classes, coordinates, or location embeddings~\cite{Planet,ISNs,Pigeon,GeoCLIP}. Retrieval-based methods instead match queries against geo-referenced observations~\cite{VPR_Survey}. For VPR, learned global descriptors~\cite{NetVLAD,CosPlace,MixVPR,Eigenplaces,SALAD} and pretrained visual features~\cite{AnyLoc} support matching under viewpoint and appearance changes. Local-region representations address partial visual overlap~\cite{SegVLAD,MuSSelV}, while efficient representation designs reduce the cost of large-scale retrieval~\cite{SuperVLAD,WeiToP}.

Cross-view geo-localization broadens the reference modality by matching ground views to overhead imagery~\cite{CVM-Net,SAFA,Cvlnet,Transgeo,Sample4geo} or maps~\cite{Orienternet,RHO}; video-based extensions additionally exploit temporal context~\cite{GAMa,GAReT,X2Localizer}. In these retrieval settings, reference coverage follows the available imagery or map data. S2EGL investigates a complementary reference representation: a geographically indexed Earth embedding field that supports dense search without constructing a gallery of labeled reference images.

\paragraph{Earth Embeddings and Cross-modal Alignment.} Geospatial representation learning characterises locations through complementary sources of information, including EO observations, geographic coordinates, and place semantics~\cite{EarthEmbeddingIntro}. Contrastive learning enables alignment across these modalities~\cite{SatCLIP,GAIR,UniGeoCLIP}. TESSERA~\cite{Tessera,Tesserav2} and AlphaEarth Foundations~\cite{Alphaearth} provide spatially dense, precomputed embedding fields that capture physical and environmental characteristics. POI-based representations capture urban functional semantics~\cite{Calliper}, while physical--functional alignment integrates such semantics into Earth embeddings~\cite{AETHER,PURE}. The utility of these representations varies across downstream tasks~\cite{CityRep}. For street-view retrieval, a particular challenge arises from the mismatch in spatial support: a street-view image captures its surrounding environment from a specific viewpoint, whereas its corresponding Earth embedding is indexed at a single spatial cell. This motivates investigating single-cell and neighbourhood-aware alignment across different Earth embedding sources, while retaining a compact, precomputable gallery for dense retrieval.

%% file: sections/method.tex
\section{Methodology}\label{sec:method}

\subsection{Problem Formulation}
Given a street-view image $I_i$, S2EGL retrieves its location from an Earth embedding field. Let $\mathcal{E}:\Omega\rightarrow\mathbb{R}^{d_e}$ be an EO-derived field over geographic region $\Omega$. We discretize the valid field into $\mathcal{G}=\{g_m\}_{m=1}^{M}$, with reference vector $\mathbf{e}_m=\mathcal{E}(g_m)$. Training pairs $\mathcal{D}=\{(I_i,g_i)\}_{i=1}^N$ associate each image with its matched Earth cell. Several images can share a cell.

A model computes compatibility $S(I_i,g_m)$ and predicts
\begin{equation}
\hat g_i=\arg\max_{g_m\in\mathcal{G}}S(I_i,g_m).
\end{equation}
We study pointwise cross-representation alignment (CRA), followed by local spatial aggregation with SEEK. The reference field is available independently of which cells have street-view annotations.

\subsection{Cross-Representation Alignment}
An image encoder $F_\theta$ and projection head $P_\phi$ map the query to a shared retrieval space. A second head $G_\psi$ projects the Earth embedding:
\begin{equation}
\begin{aligned}
\mathbf q_i&=\operatorname{norm}(P_\phi(F_\theta(I_i))),\\
\mathbf u_m&=\operatorname{norm}(G_\psi(\mathbf e_m)),
\end{aligned}
\end{equation}
where both vectors have dimension $d$ and $\operatorname{norm}$ denotes $\ell_2$ normalization. Pointwise compatibility is their inner product,
$S_{\mathrm{pt}}(I_i,g_m)=\mathbf q_i^\top\mathbf u_m$.

CRA uses a symmetric pairwise contrastive loss. For a mini-batch of $B$ paired rows, define
\begin{equation}
\ell(Q,U)=-\frac{1}{B}\sum_{i=1}^B
\log\frac{\exp(\mathbf q_i^\top\mathbf u_i/\tau)}
{\sum_{j=1}^B\exp(\mathbf q_i^\top\mathbf u_j/\tau)}.
\end{equation}
Then $\mathcal L_{\mathrm{NCE}}=\tfrac12[\ell(Q,U)+\ell(U,Q)]$. CRA additionally uses paired mean-squared-error and cosine alignment:
\begin{equation}\label{eq:alignment}
\begin{split}
\mathcal L_{\mathrm{align}}={}&\mathcal L_{\mathrm{NCE}}
+0.25\times\frac{1}{Bd}\sum_i\|\mathbf q_i-\mathbf u_i\|_2^2\\
&+0.25\times\frac{1}{B}\sum_i(1-\mathbf q_i^\top\mathbf u_i).
\end{split}
\end{equation}
These auxiliary penalties encourage pair agreement and are retained as part of the implemented baseline. The contrastive positives are paired rows, rather than all rows sharing a cell; repeated-cell rows are not merged in this training objective. CRA jointly updates $F_\theta$, $P_\phi$, and $G_\psi$ and initializes SEEK.

\subsection{SEEK: Spatial Earth-Embedding Kernel}
\subsubsection{Center-Surround Earth Basis}
A street view observes a spatially extended environment, whereas its matched cell is pointwise. Geographic proximity motivates using related local observations~\cite{FirstLaw}; local context may help bridge differences in viewpoint, visual footprint, and coordinate assignment. SEEK preserves a center vector and a surrounding context vector separately. We use ``center-surround'' as a descriptive analogy to local spatial filtering~\cite{CSR,IsoDoG}.

For each candidate cell, let $\mathcal N_8(m)$ be its valid one-hop queen neighbors. We construct
\begin{equation}\label{eq:basis}
\mathbf b_m^c=\mathbf u_m,\qquad
\mathbf b_m^q=\operatorname{norm}\!\left(
\frac{1}{|\mathcal N_8(m)|}\sum_{n\in\mathcal N_8(m)}\mathbf u_n\right).
\end{equation}
Out-of-grid and invalid cells are excluded; a cell without valid neighbors falls back to its center vector. The main basis is $\mathbf B_m=[(\mathbf b_m^c)^\top;(\mathbf b_m^q)^\top]\in\mathbb R^{2\times d}$. It uses Earth features alone and does not require street-view labels at each candidate location.

We also study a rook-neighbor mean, four directional finite differences, and a Laplacian residual, drawing on differential operators used in scale-space image analysis~\cite{Scale-Space}. The implemented Laplacian is the normalized center-minus-rook-mean vector. The four gradients count as four basis vectors. These variants test the usefulness of additional local operators; the main SEEK model uses only the center and queen mean.

\subsubsection{Shared Kernel Weights}
SEEK combines the $K$ basis components with learned weights shared across queries. In the main experiments, a constant-conditioned generator implements
\begin{equation}
\mathbf w=\mathbf w_0+H_\eta(1),\qquad\mathbf w\in\mathbb R^K.
\end{equation}
The trainable base vector $\mathbf w_0$ is initialized to select the center. Since the generator receives a constant input, its deterministic inference-time output has the capacity of a directly learned vector. It provides a common implementation interface with the conditioned variants used in the ablations. Neither non-negativity nor a sum-to-one constraint is imposed. The kernel is a spatial aggregation rule, rather than a positive-definite kernel function.

Compatibility is
\begin{equation}\label{eq:seek_score}
S_{\mathrm{SEEK}}(I_i,g_m)=\sum_{k=1}^K w_k\,\mathbf q_i^\top\mathbf b_m^k.
\end{equation}
SEEK freezes $G_\psi$ and fine-tunes $F_\theta$, $P_\phi$, and the weight generator. Keeping the Earth projection fixed allows its local basis to be cached throughout fine-tuning.

\subsubsection{Neighborhood Supervision}
The basis radius and the positive-supervision radius are distinct. The main experiments use a one-hop aggregation basis but distance-decayed \emph{two-hop} positive supervision. Let
\begin{equation}
\begin{aligned}
\mathcal P_i&=\{g\in\mathcal G:d_\infty(g,g_i)\le r_+\},\\
a_{ip}&=\exp[-d_\infty(g_p,g_i)/\tau_p],
\end{aligned}
\end{equation}
where $d_\infty$ is grid Chebyshev distance, $r_+=2$ in the main benchmark, and $\tau_p=1.5$. Thus an interior training query has up to 25 positive cells, while its reference descriptor still uses the one-hop center--queen basis.

With normalized relevance $\bar a_{ip}=a_{ip}/\sum_{p'\in\mathcal P_i}a_{ip'}$, the field loss is
\begin{equation}
\begin{split}
\mathcal L_{\mathrm{field}}=-\frac{1}{B}\sum_i\sum_{p\in\mathcal P_i}
\bar a_{ip}\\
\times\log\frac{\exp[S_{\mathrm{SEEK}}(I_i,g_p)/\tau]}
{\sum_{m\in\mathcal C_i}\exp[S_{\mathrm{SEEK}}(I_i,g_m)/\tau]}.
\end{split}
\end{equation}
Here $\mathcal C_i$ includes the valid positives and in-batch center negatives, excluding centers already in $\mathcal P_i$ or sharing the query's coordinate key. This prevents those neighborhood references from simultaneously serving as negatives for that query.

We add center preservation and a weak weight prior:
\begin{equation}
\mathcal L_c=\frac{1}{B}\sum_i(1-\mathbf q_i^\top\mathbf b_{g_i}^c),\qquad
\mathcal L_w=\frac{1}{K}\|\mathbf w-\mathbf o_c\|_2^2,
\end{equation}
where $\mathbf o_c$ selects the center component. The factor $1/K$ matches the mean-squared-error reduction used in the implementation. The complete objective is
\begin{equation}
\mathcal L_{\mathrm{SEEK}}=\mathcal L_{\mathrm{field}}+
\lambda_c\mathcal L_c+\lambda_w\mathcal L_w.
\end{equation}
The center term maintains location-specific agreement while the field objective introduces surrounding context. Positive neighborhoods are derived from training coordinates and the reference field; they can include cells that also serve as validation or test centers in the within-city split.

\subsection{Dense Retrieval}
Shared weights permit each candidate to be aggregated offline into
\begin{equation}
\widetilde{\mathbf u}_m=\sum_k w_k\mathbf b_m^k,
\qquad S_{\mathrm{SEEK}}(I_i,g_m)=\mathbf q_i^\top\widetilde{\mathbf u}_m.
\end{equation}
This is an exact algebraic reduction to maximum-inner-product search. The fused reference is $d$-dimensional; its constituent basis occupies $Kd$ values before fusion. We do not normalize the fused vector again, since candidate-dependent normalization would change the score in Eq.~\ref{eq:seek_score}. Online retrieval encodes the query and searches cached descriptors, without a reference-side image encoder.

For a query-conditioned kernel, the corresponding exact interface instead uses $[w_1(I)\mathbf q;\ldots;w_K(I)\mathbf q]$ and concatenated reference basis vectors in $Kd$ dimensions. Such variants remain indexable, but cannot generally use a single fixed $d$-dimensional fused reference. The shared-weight design is selected for this storage and search property.

%% file: sections/benchmark.tex
\section{Benchmark for S2EGL}
\subsection{SEE Dataset}
We construct the \textbf{S}treet-view--\textbf{E}arth \textbf{E}mbedding (\textbf{SEE}) dataset by matching geotagged street-view images to their corresponding Earth embedding cells. The dataset supports two evaluation settings: retrieval from cells with street-view annotations and exhaustive search over all valid Earth embedding cells in the study cities.

\subsubsection{Street View and Splits}
We use street-view images from 23 metropolitan areas in GSV-Cities~\cite{GSV-cities}. Within each city, images matched to the same Earth cell are grouped together before splitting the data into training, validation, and test sets. As shown in Table~\ref{tab:see_split_stats}, the three sets contain 422,613, 52,722, and 52,313 images, respectively. They cover 95,155 training cells, 11,895 validation cells, and 11,895 test cells. No matched center cell, panorama identifier, or cell coordinate key is shared across splits.

\input{Tables/SEE_dataset}

\subsubsection{Earth Embeddings}
We mainly use $64d$ AlphaEarth embeddings from 2025~\cite{Alphaearth}, $128d$ TESSERA embeddings from 2024~\cite{Tessera,Tesserav2} and $128d$ AETHER embeddings~\cite{AETHER}. AlphaEarth combines information from multiple Earth observation data sources, while TESSERA captures temporal spectral information. AETHER builds on AlphaEarth by incorporating point-of-interest (POI) information about urban functions.

Each reference cell is associated with an embedding vector, a geographic coordinate, and a cell index. We align the three embedding sources to a common candidate indexing scheme and match each street-view image to a valid cell using its coordinates. The median distance between the image coordinates and the matched cell centers is 3.99 m. Across the 23 cities, the exhaustive gallery contains 315,337,264 valid cells, including those without street-view annotations. We use the same set of candidate cells for CRA and SEEK.

\subsection{Evaluation Protocol}
We report recall as the percentage of query images for which the matched Earth cell appears among the top-ranked candidates. Results are averaged over all queries rather than over cities. $\mathrm{R}@K$measures recall within the top K candidates. For a percentage cutoff such as $\mathrm{R}@0.01\%$, we set $K=\lceil0.0001M\rceil$, where $M$ is the gallery size. Both metrics are based on retrieval rank rather than geographic distance.

\subsubsection{Labeled Gallery}
The labeled gallery contains one reference embedding for each distinct Earth cell matched to a test image. We evaluate 52,313 queries against 11,895 candidate cells. All 23 cities are included in a single gallery, and the model is not given the city of the query. We report $\mathrm{R}@1$, $\mathrm{R}@10$, $\mathrm{R}@100$, and $\mathrm{R}@1000$.

The rank of the matched cell is one plus the number of candidates with a strictly higher similarity score. Candidates with equal scores share the best rank. All candidate scores, including that of the matched cell, are taken from the same matrix product.

\subsubsection{Exhaustive Gallery}
In the exhaustive setting, we search all 315,337,264 valid Earth cells across the 23 cities. We report recall at the top 0.001\%, 0.01\%, 0.1\%, and 1\% of the gallery, corresponding to 3,154, 31,534, 315,338, and 3,153,373 candidates, respectively. These metrics measure how well the model narrows down the search space, rather than whether it retrieves the exact location at rank 1.

%% file: Tables/SEE_dataset.tex
\begin{table}[t]
\centering
\caption{\textbf{Overview of the SEE dataset.} The labeled gallery contains the distinct Earth cells matched to street-view images in each split. The exhaustive gallery contains all valid reference cells across the 23 cities.}
\label{tab:see_split_stats}
{\small\setlength{\tabcolsep}{5pt}
\begin{tabular}{@{}lrrr@{}}
\toprule[1.5pt]
\textbf{Subset} & \textbf{Train} & \textbf{Validation} & \textbf{Test} \\
\midrule
\textbf{Images} & 422,613 & 52,722 & 52,313 \\
\textbf{Labeled Gallery} & 95,155 & 11,895 & 11,895 \\
\midrule
\textbf{Cities} & \multicolumn{3}{r}{23} \\
\textbf{Exhaustive Gallery} & \multicolumn{3}{r}{315,337,264} \\
\bottomrule[1.5pt]
\end{tabular}}

\end{table}

%% file: sections/experiments.tex
\section{Experiments}
\subsection{Implementation Details}
We evaluate six image encoders: ResNet-50~\cite{ResNet}, ConvNeXt-Base~\cite{Convnet}, CLIP ViT-B/16~\cite{CLIP}, MAE ViT-B~\cite{MAE}, DINOv2 ViT-B~\cite{Dinov2}, and DINOv3 ViT-B~\cite{Dinov3}. The image projection head consists of two linear layers with a hidden dimension of 512, while the Earth projection head uses a hidden dimension of 256. Both heads use layer normalization, GELU, and a dropout rate of 0.1. The output dimension is 64 for AlphaEarth and 128 for TESSERA and AETHER. We train a separate alignment model for each encoder and Earth embedding source.

All images are resized to $224\times224$. Models are trained using AdamW with a batch size of $256$, a base learning rate of $5\times10^{-5}$, a backbone learning-rate multiplier of $0.1$, and a weight decay of $0.05$ We set $\tau=0.07$ and use mixed precision, gradient clipping at $1.0$, and city-balanced sampling. We train for up to $120$ epochs with a random seed of $42$ and select checkpoints based on global validation $\mathrm{R}@10$. Early stopping requires a minimum improvement of $10^{-4}$, with a patience of $12$ epochs after a $10$-epoch warm-up for CRA and $10$ epochs after a $5$-epoch warm-up for SEEK. CRA is trained using the objective in Eq.~\ref{eq:alignment}

We initialize SEEK from the corresponding CRA checkpoint and freeze the Earth projection head. The shared kernel weights are generated by an MLP with a constant input, two hidden layers of width $256$ and a dropout rate of $0.1$. Unless otherwise specified, we use the center–queen basis with $r_+=2$, $\tau_p=1.5$, $\lambda_c=0.1$, and $\lambda_w=0.001$. For exhaustive evaluation, both query encoding and search use FP32. All experiments use NVIDIA RTX PRO 6000 Blackwell GPUs, and the search-time measurements are conducted on a single GPU.

\input{Tables/main_performance}

\subsection{Main Results}
Table~\ref{tab:main_performance} shows the S2EGL results for six image encoders and three Earth embedding sources. Even without reference images, CRA achieves an $\mathrm{R}@1$ of 15.1\% on the labeled gallery using DINOv2 and AlphaEarth. CLIP and DINOv2 generally perform well at small retrieval ranks, whereas ConvNeXt and DINOv3 are more competitive when larger sets of candidates are retrieved. No single image encoder performs best across all metrics.

SEEK improves recall on the labeled gallery for all nine evaluated encoder–embedding combinations. With DINOv2, R@1 increases from 15.1\% to 16.9\% for AlphaEarth, from 6.9\% to 12.7\% for TESSERA, and from 14.8\% to 18.8\% for AETHER. DINOv2 with AETHER also achieves the highest R@10 of 43.1\%. These results suggest that incorporating neighboring Earth cells during training and retrieval helps identify the correct location. While DINOv2 and CLIP perform well at $\mathrm{R}@1$ and $\mathrm{R}@10$, DINOv3 with AETHER achieves the highest $\mathrm{R}@100$ of 78.6\%.

On the exhaustive gallery, SEEK improves recall at all four percentage cutoffs for each of the nine evaluated configurations. With DINOv2 and AlphaEarth, $\mathrm{R}@0.001\%$ increases from 20.8\% to 22.5\%, and $\mathrm{R}@1\%$ increases from 80.3\% to 84.5\%. The improvements are larger for TESSERA, where $\mathrm{R}@0.001\%$ increases from 8.2\% to 16.0\% and R@1\% from 68.7\% to 84.7\%. TESSERA benefits the most from SEEK among the three evaluated Earth embedding sources.

Among all evaluated models, DINOv2 with AETHER and SEEK achieves the highest $\mathrm{R}@0.001\%$ and $\mathrm{R}@0.01\%$, at 24.8\% and 43.8\%, respectively. DINOv3 with AETHER and SEEK achieves an $\mathrm{R}@1\%$ of 91.0\%. At $\mathrm{R}@1\%$, the best result is achieved by the ConvNeXt–AlphaEarth CRA baseline (91.1\%), closely followed by DINOv3 with AETHER and SEEK (91.0\%).

These results suggest that Earth embeddings can be used to narrow down the search space for geo-localization. For example, DINOv2 with AlphaEarth and SEEK retains the matched cell for 84.5\% of queries when retrieving only the top 1\% of the exhaustive gallery. However, this still leaves more than three million candidate cells. Further ranking or geometric refinement is therefore needed to obtain a precise location. We leave the evaluation of such a coarse-to-fine system to future work.

\subsection{Ablation Studies}
\input{Tables/seek_ablations}
To examine the design choices in spatial aggregation, we additionally study a query-and-heading-conditioned (QH) variant of SEEK. This variant generates kernel weights from the query embedding and camera heading, while our main model uses weights shared across all queries.  Table~\ref{tab:basis} compares different spatial bases under the conditioned kernel and two-hop supervision. Using only the center cell gives an $\mathrm{R}@0.001\%$ of 17.3\%. Adding the mean of the four rook neighbors increases recall to 22.2\%, while using all eight queen neighbors increases it to 22.5\%. Adding gradients, a Laplacian, or more basis components does not improve upon the center–queen combination. We therefore use the center–queen basis in our main experiments, as it achieves the highest recall with only two basis vectors.

Table~\ref{tab:objectives} evaluates the loss components and different ways of combining the spatial basis vectors. With the same loss terms, learning the kernel weights increases $\mathrm{R}@0.001\%$ from 14.4\% to 22.5\% compared with fixed equal weights. Removing the center preservation term reduces $\mathrm{R}@0.001\%$ to 18.6\%, suggesting that retaining information from the center cell is important. The weight prior has little effect on recall in this experiment.

The shared and query-and-heading-conditioned kernels both achieve an $\mathrm{R}@0.001\%$ of 22.5\%. Their $\mathrm{R}@1\%$ values are also similar, at 84.5\% and 84.7\%, respectively. Unlike the conditioned kernel, the shared kernel does not require camera heading or query-specific weights. It allows us to combine the basis vectors offline into a single 64-dimensional descriptor for each AlphaEarth cell. We therefore use shared weights in the main experiments.

\subsection{Storage and Search Efficiency}
\input{Tables/descriptor_cost}
\input{Tables/full_gallery_cost}
One advantage of S2EGL is the use of low-dimensional, precomputed Earth embeddings. To examine this advantage, we compare the storage requirements and search times of SEEK with descriptor dimensions commonly used in VPR, CVGL, and coordinate-based geo-localization.

Table~\ref{tab:cost} compares storage and exact search time using synthetic galleries of one million descriptors. The 64- and 128-dimensional descriptors used by SEEK require only 0.256 GB and 0.512 GB, with search times of 0.32 ms and 0.48 ms, respectively. In comparison, the higher-dimensional descriptors require 2.048–33.792 GB and take 1.98–21.18 ms to search. Compared with the 64-dimensional AlphaEarth setting, these higher-dimensional vectors require 8–132 times as much storage and take approximately 6–66 times as long to search.

The difference in storage becomes more significant when scaling to the full gallery of 315,337,264 cells. At this scale, storing FP32 descriptors with the dimensions of GeoCLIP, Sample4Geo, NetVLAD/CVM-Net, and SALAD would require approximately 0.65, 1.29, 5.17, and 10.66 TB, respectively, exceeding the available memory in our experimental setup. We therefore do not benchmark these higher-dimensional descriptors at this scale. Instead, Table~\ref{tab:full_cost} reports full-gallery search times for SEEK using AlphaEarth and TESSERA. The 64-dimensional AlphaEarth gallery occupies 80.73 GB and fits on a single GPU, allowing exact top-1 search in 0.061 s. The 128-dimensional TESSERA gallery occupies 161.45 GB and is streamed from CPU memory, resulting in a search time of 5.712 s. The difference in search time reflects both descriptor dimension and how the gallery is stored.

%% file: Tables/main_performance.tex
\providecommand{\crossbest}[1]{\underline{#1}}
\providecommand{\seekbest}[1]{\textbf{#1}}
\providecommand{\tablebest}[1]{$^{\dagger}$#1}
\begin{table*}[t]
\centering
\caption{\textbf{S2EGL results on the SEE dataset. } We evaluate 52,313 test queries against the labeled gallery of 11,895 cells and the exhaustive gallery of 315,337,264 cells. All recall values are reported as percentages. \#params denotes the total number of parameters for CRA and the number of additional parameters for SEEK. Parenthesized $\Delta$ values show the improvement over CRA with the same image encoder and Earth embedding source, in percentage points, before rounding. \underline{Underlined} and \textbf{bold} values indicate the best CRA and SEEK results for each embedding source, respectively. $\dagger$ indicates the overall best result for each metric. Ties are determined at the displayed precision. All SEEK models use shared center–queen weights and two-hop supervision.}
\label{tab:main_performance}
{\small
\setlength{\tabcolsep}{0.85pt}
\begin{tabular}{@{}clrrrrrrrrrrrrrrrrr@{}}
\toprule[1.5pt]
\multirow{2}{*}{\textbf{Method}} & \multicolumn{1}{c}{\multirow{2}{*}{\textbf{$F_\theta$}}} & \multirow{2}{*}{\textbf{\#params}} & \multicolumn{8}{c}{\textbf{Labeled Gallery}} & \multicolumn{8}{c}{\textbf{Exhaustive Gallery}} \\
\cmidrule(lr){4-11}\cmidrule(lr){12-19}
& & & \multicolumn{2}{c}{@1 {\scriptsize ($\Delta$)}} & \multicolumn{2}{c}{@10 {\scriptsize ($\Delta$)}} & \multicolumn{2}{c}{@100 {\scriptsize ($\Delta$)}} & \multicolumn{2}{c}{@1000 {\scriptsize ($\Delta$)}} & \multicolumn{2}{c}{@0.001\% {\scriptsize ($\Delta$)}} & \multicolumn{2}{c}{@0.01\% {\scriptsize ($\Delta$)}} & \multicolumn{2}{c}{@0.1\% {\scriptsize ($\Delta$)}} & \multicolumn{2}{c}{@1\% {\scriptsize ($\Delta$)}} \\
\midrule[1.5pt]
\multicolumn{19}{l}{\cellcolor{gray!15}\textit{AlphaEarth}} \\
\multirow{6}{*}{\rot{\makecell{Cross-\\Rep. Align.}}} & ResNet-50 & 24.6M & 4.8 &  & 22.8 &  & 64.2 &  & 94.2 &  & 8.0 &  & 25.6 &  & 54.9 &  & 81.7 &  \\
 & ConvNeXt-B & 88.2M & 6.1 &  & 29.2 &  & 75.0 &  & \tablebest{\crossbest{98.5}} &  & 11.0 &  & 33.6 &  & \crossbest{67.2} &  & \tablebest{\crossbest{91.1}} &  \\
 & CLIP ViT-B/16 & 86.3M & 14.9 &  & 39.4 &  & 71.1 &  & 91.3 &  & \crossbest{21.0} &  & \crossbest{39.4} &  & 60.9 &  & 79.4 &  \\
 & MAE ViT-B & 86.3M & 4.1 &  & 21.8 &  & 66.2 &  & 97.0 &  & 7.2 &  & 25.2 &  & 57.5 &  & 86.4 &  \\
 & DINOv3 ViT-B & 86.1M & 9.2 &  & 35.1 &  & \crossbest{77.0} &  & 96.9 &  & 15.5 &  & 38.3 &  & 67.0 &  & 88.3 &  \\
 & DINOv2 ViT-B & 87.0M & \crossbest{15.1} &  & \crossbest{39.6} &  & 71.9 &  & 92.0 &  & 20.8 &  & \crossbest{39.4} &  & 61.3 &  & 80.3 &  \\
\noalign{\vskip 2pt}\hdashline\noalign{\vskip 2pt}
\multirow{3}{*}{\rot{\fontsize{8}{10}\selectfont\textbf{+ SEEK}}} & CLIP ViT-B/16 & +0.07M & \seekbest{16.9} & {\scriptsize (+1.9)} & 41.6 & {\scriptsize (+2.2)} & 74.6 & {\scriptsize (+3.5)} & 94.7 & {\scriptsize (+3.4)} & \seekbest{22.8} & {\scriptsize (+1.8)} & 41.6 & {\scriptsize (+2.2)} & 64.4 & {\scriptsize (+3.5)} & 83.6 & {\scriptsize (+4.2)} \\
 & DINOv3 ViT-B & +0.07M & 11.2 & {\scriptsize (+2.0)} & 37.5 & {\scriptsize (+2.4)} & \seekbest{78.4} & {\scriptsize (+1.4)} & \seekbest{97.8} & {\scriptsize (+0.9)} & 17.7 & {\scriptsize (+2.1)} & 40.4 & {\scriptsize (+2.2)} & \seekbest{69.6} & {\scriptsize (+2.6)} & \seekbest{90.2} & {\scriptsize (+1.9)} \\
 & DINOv2 ViT-B & +0.07M & \seekbest{16.9} & {\scriptsize (+1.8)} & \seekbest{41.9} & {\scriptsize (+2.3)} & 75.4 & {\scriptsize (+3.5)} & 95.2 & {\scriptsize (+3.1)} & 22.5 & {\scriptsize (+1.6)} & \seekbest{41.9} & {\scriptsize (+2.5)} & 65.2 & {\scriptsize (+3.9)} & 84.5 & {\scriptsize (+4.2)} \\
\midrule
\multicolumn{19}{l}{\cellcolor{gray!15}\textit{TESSERA}} \\
\multirow{6}{*}{\rot{\makecell{Cross-\\Rep. Align.}}} & ResNet-50 & 24.7M & 2.8 &  & 15.4 &  & 53.3 &  & 91.4 &  & 3.6 &  & 14.5 &  & 40.2 &  & 73.1 &  \\
 & ConvNeXt-B & 88.2M & 3.6 &  & 20.1 &  & 64.5 &  & \crossbest{97.5} &  & 5.2 &  & 20.4 &  & \crossbest{52.3} &  & \crossbest{85.2} &  \\
 & CLIP ViT-B/16 & 86.3M & 6.8 &  & 24.5 &  & 57.9 &  & 86.8 &  & \crossbest{8.3} &  & 21.5 &  & 42.9 &  & 67.8 &  \\
 & MAE ViT-B & 86.3M & 2.6 &  & 15.7 &  & 57.0 &  & 95.4 &  & 3.7 &  & 16.1 &  & 45.3 &  & 80.2 &  \\
 & DINOv3 ViT-B & 86.2M & 4.9 &  & 23.4 &  & \crossbest{64.9} &  & 95.1 &  & 6.9 &  & \crossbest{22.3} &  & 51.1 &  & 80.7 &  \\
 & DINOv2 ViT-B & 87.1M & \crossbest{6.9} &  & \crossbest{25.0} &  & 58.8 &  & 87.9 &  & 8.2 &  & 21.7 &  & 43.6 &  & 68.7 &  \\
\noalign{\vskip 2pt}\hdashline\noalign{\vskip 2pt}
\multirow{3}{*}{\rot{\fontsize{8}{10}\selectfont\textbf{+ SEEK}}} & CLIP ViT-B/16 & +0.07M & 12.6 & {\scriptsize (+5.8)} & \seekbest{36.0} & {\scriptsize (+11.5)} & 71.6 & {\scriptsize (+13.6)} & 95.8 & {\scriptsize (+9.0)} & \seekbest{16.4} & {\scriptsize (+8.1)} & \seekbest{35.1} & {\scriptsize (+13.5)} & 61.3 & {\scriptsize (+18.4)} & 84.7 & {\scriptsize (+16.9)} \\
 & DINOv3 ViT-B & +0.07M & 8.7 & {\scriptsize (+3.8)} & 32.3 & {\scriptsize (+8.9)} & \seekbest{74.1} & {\scriptsize (+9.2)} & \seekbest{97.9} & {\scriptsize (+2.9)} & 12.3 & {\scriptsize (+5.4)} & 33.2 & {\scriptsize (+10.9)} & \seekbest{64.0} & {\scriptsize (+12.9)} & \seekbest{89.4} & {\scriptsize (+8.7)} \\
 & DINOv2 ViT-B & +0.07M & \seekbest{12.7} & {\scriptsize (+5.8)} & 35.9 & {\scriptsize (+10.9)} & 72.0 & {\scriptsize (+13.2)} & 96.3 & {\scriptsize (+8.4)} & 16.0 & {\scriptsize (+7.7)} & 34.6 & {\scriptsize (+12.8)} & 61.2 & {\scriptsize (+17.7)} & 84.7 & {\scriptsize (+16.1)} \\
\midrule
\multicolumn{19}{l}{\cellcolor{gray!15}\textit{AETHER}} \\
\multirow{6}{*}{\rot{\makecell{Cross-\\Rep. Align.}}} & ResNet-50 & 24.7M & 4.8 &  & 22.4 &  & 63.3 &  & 94.1 &  & 7.4 &  & 24.3 &  & 52.7 &  & 80.4 &  \\
 & ConvNeXt-B & 88.2M & 5.9 &  & 27.8 &  & 74.4 &  & \tablebest{\crossbest{98.5}} &  & 10.0 &  & 31.9 &  & \crossbest{65.5} &  & \crossbest{90.3} &  \\
 & CLIP ViT-B/16 & 86.3M & \crossbest{15.0} &  & 38.1 &  & 69.0 &  & 90.2 &  & \crossbest{20.1} &  & 37.4 &  & 57.9 &  & 77.1 &  \\
 & MAE ViT-B & 86.3M & 3.8 &  & 20.5 &  & 65.4 &  & 97.0 &  & 6.5 &  & 24.3 &  & 56.3 &  & 85.7 &  \\
 & DINOv3 ViT-B & 86.2M & 8.9 &  & 34.1 &  & \crossbest{76.3} &  & 96.9 &  & 13.9 &  & 36.5 &  & \crossbest{65.5} &  & 87.8 &  \\
 & DINOv2 ViT-B & 87.1M & 14.8 &  & \crossbest{38.7} &  & 70.4 &  & 91.2 &  & 20.0 &  & \crossbest{37.9} &  & 58.9 &  & 78.4 &  \\
\noalign{\vskip 2pt}\hdashline\noalign{\vskip 2pt}
\multirow{3}{*}{\rot{\fontsize{8}{10}\selectfont\textbf{+ SEEK}}} & CLIP ViT-B/16 & +0.07M & 18.6 & {\scriptsize (+3.6)} & 42.4 & {\scriptsize (+4.3)} & 75.4 & {\scriptsize (+6.4)} & 95.2 & {\scriptsize (+5.0)} & 24.7 & {\scriptsize (+4.5)} & 43.4 & {\scriptsize (+6.1)} & 66.4 & {\scriptsize (+8.5)} & 85.1 & {\scriptsize (+8.0)} \\
 & DINOv3 ViT-B & +0.07M & 11.6 & {\scriptsize (+2.8)} & 38.0 & {\scriptsize (+3.9)} & \tablebest{\seekbest{78.6}} & {\scriptsize (+2.3)} & \seekbest{98.0} & {\scriptsize (+1.2)} & 17.7 & {\scriptsize (+3.8)} & 41.0 & {\scriptsize (+4.6)} & \tablebest{\seekbest{70.3}} & {\scriptsize (+4.8)} & \seekbest{91.0} & {\scriptsize (+3.2)} \\
 & DINOv2 ViT-B & +0.07M & \tablebest{\seekbest{18.8}} & {\scriptsize (+4.0)} & \tablebest{\seekbest{43.1}} & {\scriptsize (+4.4)} & 75.6 & {\scriptsize (+5.2)} & 95.5 & {\scriptsize (+4.3)} & \tablebest{\seekbest{24.8}} & {\scriptsize (+4.8)} & \tablebest{\seekbest{43.8}} & {\scriptsize (+5.9)} & 66.7 & {\scriptsize (+7.8)} & 85.4 & {\scriptsize (+7.0)} \\
\bottomrule[1.5pt]
\end{tabular}}

\end{table*}

%% file: Tables/seek_ablations.tex
\begin{table*}[t]
\centering
\newlength{\ablationwidth}
\setlength{\ablationwidth}{0.49\textwidth}
\begin{minipage}[t]{\ablationwidth}
\vspace{0pt}
\caption{\textbf{Ablation of spatial basis components.} All models use DINOv2 and AlphaEarth with two-hop supervision and query-and-heading-conditioned (QH) weights instead of the shared weights used in our main experiments. $K$ denotes the number of basis vectors.}
\label{tab:basis}
\end{minipage}\hfill
\begin{minipage}[t]{\ablationwidth}
\vspace{0pt}
\caption{\textbf{Ablation of loss terms and kernel weights.} All models use DINOv2 and AlphaEarth with the center–queen basis and two-hop supervision. QH denotes query and heading conditioning. When enabled, $\lambda_c=0.1$ and $\lambda_w=0.001$.
}
\label{tab:objectives}
\end{minipage}
\par
\begin{minipage}[t]{\ablationwidth}
\vspace{0pt}
\centering
\small\renewcommand{\arraystretch}{1.1}\setlength{\tabcolsep}{2pt}
\input{Tables/basis_ablation}
\end{minipage}\hfill
\begin{minipage}[t]{\ablationwidth}
\vspace{0pt}
\centering
\small\renewcommand{\arraystretch}{1.1}\setlength{\tabcolsep}{2pt}
\input{Tables/objective_ablation}
\end{minipage}
\end{table*}

%% file: Tables/basis_ablation.tex
\begin{tabular*}{\ablationwidth}{@{\extracolsep{\fill}}cccccrrr@{}}
\toprule[1.5pt]
\multicolumn{5}{c}{\textbf{Basis}} & \multirow{2}{*}{\textbf{$K$}} & \multicolumn{2}{c}{\textbf{Exhaustive}} \\
\cmidrule(lr){1-5}\cmidrule(lr){7-8}
$\mathbf b^c$ & $\mathbf b^{\mathrm{rook}}$ & $\mathbf b^{\mathrm{queen}}$ & $\mathbf b^{\mathrm{grad}}$ & $\mathbf b^{\mathrm{lap}}$ & & R@0.001\% & R@1\% \\
\midrule
$\checkmark$ & -- & -- & -- & -- & 1 & 17.3 & 82.5 \\
$\checkmark$ & $\checkmark$ & -- & -- & -- & 2 & \underline{22.2} & \underline{84.6} \\
$\checkmark$ & -- & $\checkmark$ & -- & -- & 2 & \textbf{22.5} & \textbf{84.7} \\
$\checkmark$ & -- & -- & $\checkmark$ & -- & 5 & 17.3 & 82.7 \\
$\checkmark$ & -- & -- & -- & $\checkmark$ & 2 & 20.5 & 84.2 \\
\noalign{\vskip 1.5pt}\hdashline[1.5pt/1.5pt]\noalign{\vskip 1.5pt}
$\checkmark$ & $\checkmark$ & $\checkmark$ & -- & $\checkmark$ & 4 & 21.8 & \underline{84.6} \\
$\checkmark$ & $\checkmark$ & $\checkmark$ & $\checkmark$ & $\checkmark$ & 8 & 21.9 & 84.5 \\
\bottomrule[1.5pt]
\end{tabular*}%

%% file: Tables/objective_ablation.tex
\begin{tabular*}{\ablationwidth}{@{\extracolsep{\fill}}ccclrr@{}}
\toprule[1.5pt]
\multicolumn{3}{c}{\textbf{Loss}} & \multirow{2}{*}{\textbf{Kernel}} & \multicolumn{2}{c}{\textbf{Exhaustive}} \\
\cmidrule(lr){1-3}\cmidrule(lr){5-6}
$\mathcal L_{\mathrm{field}}$ & $\mathcal L_c$ & $\mathcal L_w$ & & R@0.001\% & R@1\% \\
\midrule
$\checkmark$ & $\checkmark$ & -- & Fixed equal & 14.4 & 80.3 \\
$\checkmark$ & -- & -- & QH MLP & \underline{18.6} & 83.5 \\
$\checkmark$ & -- & $\checkmark$ & QH MLP & \underline{18.6} & 82.4 \\
$\checkmark$ & $\checkmark$ & -- & QH MLP & \textbf{22.5} & \underline{84.6} \\
$\checkmark$ & $\checkmark$ & $\checkmark$ & QH MLP & \textbf{22.5} & \textbf{84.7} \\
\noalign{\vskip 1.5pt}\hdashline[1.5pt/1.5pt]\noalign{\vskip 1.5pt}
$\checkmark$ & $\checkmark$ & $\checkmark$ & Shared MLP & \textbf{22.5} & 84.5 \\
\bottomrule[1.5pt]
\end{tabular*}%

%% file: Tables/descriptor_cost.tex
\begin{table}[t]
\centering
\caption{\textbf{Storage and search time for one million descriptors.} Exact top-1 search using synthetic, normalized FP32 vectors on a single RTX PRO 6000 GPU (200 queries and 50 warm-up queries). Storage excludes coordinates, identifiers, and index metadata.}
\label{tab:cost}{\small
\setlength{\tabcolsep}{3pt}
\begin{tabular*}{\columnwidth}{@{\extracolsep{\fill}}lrrr@{}}
\toprule[1.5pt]
\textbf{Descriptor} & \textbf{$d$} & \textbf{GB} & \textbf{Search ms} \\
\midrule
GeoCLIP & 512 & 2.048 & 1.98 \\
NetVLAD / CVM-Net & 4096 & 16.384 & 10.09 \\
SALAD & 8448 & 33.792 & 21.18 \\
Sample4Geo & 1024 & 4.096 & 2.66 \\
SEEK + AlphaEarth & 64 & 0.256 & 0.32 \\
SEEK + TESSERA / AETHER & 128 & 0.512 & 0.48 \\
\bottomrule[1.5pt]
\end{tabular*}}

\end{table}

%% file: Tables/full_gallery_cost.tex
\begin{table}[t]
\centering
\caption{\textbf{Exact search over the full SEE gallery.} Median top-1 search time over ten queries after two warm-up queries, excluding image encoding and gallery preparation. RSS denotes peak process memory, including preparation, and GPU denotes peak search allocation, excluding the CUDA context.}
\label{tab:full_cost}{\small
\setlength{\tabcolsep}{3pt}
\begin{tabular}{@{}llrrrr@{}}
\toprule[1.5pt]
\textbf{Descriptor} & \textbf{Field} & \textbf{$d$} & \textbf{GB} & \textbf{Top-1 s} & \textbf{RSS / GPU GB} \\
\midrule
SEEK & AlphaEarth & 64 & 80.73 & 0.061 & 11.24 / 80.79 \\
SEEK & TESSERA  & 128 & 161.45 & 5.712 & 170.63 / 2.21 \\
\bottomrule[1.5pt]
\end{tabular}}

\end{table}

%% file: sections/discussion.tex
\section{Conclusion}
In this work, we investigate whether precomputed Earth embeddings 
can serve as an alternative to reference images for street-view geo-localization. We introduce \textbf{S2EGL} and construct the \textbf{SEE} dataset, covering 23 cities, to evaluate different image encoders and Earth embedding sources. Our cross-representation alignment (CRA) baselines show that candidate locations can be retrieved directly from Earth embeddings without a gallery of reference images. We further introduce \textbf{SEEK}, a simple method that combines information from the center cell and its neighbors. SEEK consistently improves upon the corresponding CRA baselines across both galleries for all nine tested encoder--embedding combinations. Taking DINOv2 with AlphaEarth as an example, CRA achieves an $\mathrm{R}@1\%$ of 80.3\% on the exhaustive gallery. SEEK further improves this recall to 84.5\%. Moreover, the compact Earth embeddings used in S2EGL reduce storage requirements and enable efficient large-scale retrieval. The 64-dimensional AlphaEarth gallery contains over 315 million cells, requires 80.73\,GB of descriptor storage, and supports exact top-1 search in a median of 0.061\,s on a single GPU, excluding image encoding and gallery preparation. 
Precise localization remains challenging, and our experiments are limited to known cities. Future work could investigate generalization to unseen cities and improve the ranking of retrieved candidate locations.

\section*{Acknowledgments}
Zichao Zeng is supported by the Engineering and Physical Sciences Research Council through an industrial CASE studentship with Ordnance Survey (Grant number EP/W522077/1).

%% file: main.bib
@article{VPR_Survey,
  title={Visual place recognition: A survey},
  author={Lowry, Stephanie and S{\"u}nderhauf, Niko and Newman, Paul and Leonard, John J and Cox, David and Corke, Peter and Milford, Michael J},
  journal = {IEEE Transactions on Robotics},
  volume = {32},
  number = {1},
  pages = {1--19},
  year = {2016},
  doi = {10.1109/TRO.2015.2496823}
}

@inproceedings{GeoCLIP,
  title={{GeoCLIP}: {CLIP}-inspired alignment between locations and images for effective worldwide geo-localization},
  author={Vivanco Cepeda, Vicente and Nayak, Gaurav Kumar and Shah, Mubarak},
  booktitle={Advances in Neural Information Processing Systems},
  volume={36},
  pages={8690--8701},
  year={2023}
}

@inproceedings{Pigeon,
  title={{PIGEON}: Predicting image geolocations},
  author={Haas, Lukas and Skreta, Michal and Alberti, Silas and Finn, Chelsea},
  booktitle={Proceedings of the IEEE/CVF Conference on Computer Vision and Pattern Recognition},
  pages={12893--12902},
  year={2024}
}

@inproceedings{Planet,
  title={{PlaNet} -- Photo geolocation with convolutional neural networks},
  author={Weyand, Tobias and Kostrikov, Ilya and Philbin, James},
  booktitle={European Conference on Computer Vision},
  pages={37--55},
  year={2016},
  organization={Springer}
}

@inproceedings{ISNs,
  title={Geolocation estimation of photos using a hierarchical model and scene classification},
  author={M{\"u}ller-Budack, Eric and Pustu-Iren, Kader and Ewerth, Ralph},
  booktitle={Proceedings of the European Conference on Computer Vision (ECCV)},
  pages={563--579},
  year={2018}
}

@article{GSV-cities,
  title={{GSV-Cities}: Toward appropriate supervised visual place recognition},
  author={Ali-Bey, Amar and Chaib-Draa, Brahim and Gigu{\`e}re, Philippe},
  journal={Neurocomputing},
  volume={513},
  pages={194--203},
  year={2022},
  publisher={Elsevier},
  doi={10.1016/j.neucom.2022.09.127}
}

@inproceedings{MSLS,
  title={Mapillary street-level sequences: A dataset for lifelong place recognition},
  author={Warburg, Frederik and Hauberg, S{\o}ren and L{\'o}pez-Antequera, Manuel and Gargallo, Pau and Kuang, Yubin and Civera, Javier},
  booktitle={Proceedings of the IEEE/CVF Conference on Computer Vision and Pattern Recognition},
  pages={2626--2635},
  year={2020}
}

@inproceedings{NetVLAD,
  title={{NetVLAD}: {CNN} architecture for weakly supervised place recognition},
  author={Arandjelovi{\'c}, Relja and Gronat, Petr and Torii, Akihiko and Pajdla, Tomas and Sivic, Josef},
  booktitle={Proceedings of the IEEE Conference on Computer Vision and Pattern Recognition},
  pages={5297--5307},
  year={2016}
}

@inproceedings{SALAD,
  title={Optimal transport aggregation for visual place recognition},
  author={Izquierdo, Sergio and Civera, Javier},
  booktitle={Proceedings of the IEEE/CVF Conference on Computer Vision and Pattern Recognition},
  pages={17658--17668},
  year={2024}
  
}

@article{AnyLoc,
  title={{AnyLoc}: Towards Universal Visual Place Recognition},
  author={Keetha, Nikhil and Mishra, Avneesh and Karhade, Jay and Jatavallabhula, Krishna Murthy and Scherer, Sebastian and Krishna, Madhava and Garg, Sourav},
  journal={IEEE Robotics and Automation Letters},
  volume={9},
  number={2},
  pages={1286--1293},
  year={2024},
  publisher={IEEE},
  doi={10.1109/LRA.2023.3343602}
}

@inproceedings{SegVLAD,
  title={Revisit Anything: Visual Place Recognition via Image Segment Retrieval},
  author={Garg, Kartik and Puligilla, Sai Shubodh and Kolathaya, Shishir and Krishna, Madhava and Garg, Sourav},
  booktitle={European Conference on Computer Vision},
  pages={326--343},
  year={2024},
  organization={Springer},
  url={https://arxiv.org/abs/2409.18049}
}

@article{MuSSelV,
  title={Dilated Superpixel Aggregation for Visual Place Recognition},
  author={Zeng, Zichao and Goo, June Moh and Boehm, Jan},
  journal={IEEE Robotics and Automation Letters},
  volume={11},
  number={2},
  pages={2002--2009},
  year={2026},
  doi={10.1109/LRA.2025.3645658}
}

@inproceedings{SuperVLAD,
  title={{SuperVLAD}: Compact and Robust Image Descriptors for Visual Place Recognition},
  author={Lu, Feng and Zhang, Xinyao and Ye, Canming and Dong, Shuting and Zhang, Lijun and Lan, Xiangyuan and Yuan, Chun},
    booktitle = {Advances in Neural Information Processing Systems},
    volume = {37},
    pages = {5789--5816},
    year = {2024},
}

@article{WeiToP,
  title={Faster or Stronger: Towards Flexible Visual Place Recognition via Weighted Aggregation and Token Pruning},
  author={Zeng, Zichao and Goo, June Moh and Zheng, Junwei and Fan, Weijia and Zhang, Jiaming and Stiefelhagen, Rainer and Boehm, Jan},
  journal={arXiv preprint arXiv:2605.20551},
  year={2026}
}

@inproceedings{Eigenplaces,
  title={{EigenPlaces}: Training viewpoint robust models for visual place recognition},
  author={Berton, Gabriele and Trivigno, Gabriele and Caputo, Barbara and Masone, Carlo},
  booktitle={Proceedings of the IEEE/CVF International Conference on Computer Vision},
  pages={11080--11090},
  year={2023}
}

@inproceedings{MixVPR,
  title={{MixVPR}: Feature mixing for visual place recognition},
  author={Ali-Bey, Amar and Chaib-Draa, Brahim and Gigu{\`e}re, Philippe},
  booktitle={Proceedings of the IEEE/CVF Winter Conference on Applications of Computer Vision},
  pages={2998--3007},
  year={2023}
}

@inproceedings{CosPlace,
  title={Rethinking visual geo-localization for large-scale applications},
  author={Berton, Gabriele and Masone, Carlo and Caputo, Barbara},
  booktitle={Proceedings of the IEEE/CVF Conference on Computer Vision and Pattern Recognition},
  pages={4878--4888},
  year={2022}
}

@inproceedings{G-to-AGL,
  title={Learning deep representations for ground-to-aerial geolocalization},
  author={Lin, Tsung-Yi and Cui, Yin and Belongie, Serge and Hays, James},
  booktitle={Proceedings of the IEEE Conference on Computer Vision and Pattern Recognition},
  pages={5007--5015},
  year={2015}
}

@inproceedings{CNNCVGL,
  title={Wide-area image geolocalization with aerial reference imagery},
  author={Workman, Scott and Souvenir, Richard and Jacobs, Nathan},
  booktitle={Proceedings of the IEEE International Conference on Computer Vision},
  pages={3961--3969},
  year={2015}
}

@inproceedings{GSV-OSM,
  title={You are here: Geolocation by embedding maps and images},
  author={Samano, Noe and Zhou, Mengjie and Calway, Andrew},
  booktitle={European Conference on Computer Vision},
  pages={502--518},
  year={2020},
  organization={Springer}
}

@inproceedings{Orienternet,
  title={{OrienterNet}: Visual localization in {2D} public maps with neural matching},
  author={Sarlin, Paul-Edouard and DeTone, Daniel and Yang, Tsun-Yi and Avetisyan, Armen and Straub, Julian and Malisiewicz, Tomasz and Bulo, Samuel Rota and Newcombe, Richard and Kontschieder, Peter and Balntas, Vasileios},
  booktitle={Proceedings of the IEEE/CVF Conference on Computer Vision and Pattern Recognition},
  pages={21632--21642},
  year={2023}
}

@inproceedings{Transgeo,
  title={{TransGeo}: Transformer is all you need for cross-view image geo-localization},
  author={Zhu, Sijie and Shah, Mubarak and Chen, Chen},
  booktitle={Proceedings of the IEEE/CVF Conference on Computer Vision and Pattern Recognition},
  pages={1162--1171},
  year={2022}
}

@inproceedings{Sample4geo,
  title={{Sample4Geo}: Hard negative sampling for cross-view geo-localisation},
  author={Deuser, Fabian and Habel, Konrad and Oswald, Norbert},
  booktitle={Proceedings of the IEEE/CVF International Conference on Computer Vision},
  pages={16847--16856},
  year={2023}
}

@inproceedings{Cvlnet,
  title={{CVLNet}: Cross-view semantic correspondence learning for video-based camera localization},
  author={Shi, Yujiao and Yu, Xin and Wang, Shan and Li, Hongdong},
  booktitle={Asian Conference on Computer Vision},
  pages={123--141},
  year={2022},
  organization={Springer}
}

@inproceedings{CVM-Net,
  title={{CVM-Net}: Cross-view matching network for image-based ground-to-aerial geo-localization},
  author={Hu, Sixing and Feng, Mengdan and Nguyen, Rang MH and Lee, Gim Hee},
  booktitle={Proceedings of the IEEE Conference on Computer Vision and Pattern Recognition},
  pages={7258--7267},
  year={2018}
}

@inproceedings{SAFA,
  title={Spatial-aware feature aggregation for image based cross-view geo-localization},
  author={Shi, Yujiao and Liu, Liu and Yu, Xin and Li, Hongdong},
  booktitle={Advances in Neural Information Processing Systems},
  volume={32},
  year={2019}
}

@inproceedings{RHO,
  title={{RHO}: Robust Holistic {OSM}-Based Metric Cross-View Geo-Localization},
  author={Zheng, Junwei and Dai, Ruize and Liu, Ruiping and Zeng, Zichao and Chen, Yufan and Wang, Fangjinhua and Peng, Kunyu and Yang, Kailun and Zhang, Jiaming and Stiefelhagen, Rainer},
  booktitle={Proceedings of the IEEE/CVF Conference on Computer Vision and Pattern Recognition},
  pages={33727--33737},
  year={2026}
}

@inproceedings{GAMa,
  title={{GAMa}: Cross-View Video Geo-Localization},
  author={Vyas, Shruti and Chen, Chen and Shah, Mubarak},
  booktitle={European Conference on Computer Vision},
  pages={440--456},
  year={2022},
  organization={Springer}
}

@inproceedings{GAReT,
  title={{GAReT}: Cross-View Video Geolocalization with Adapters and Auto-Regressive Transformers},
  author={Pillai, Manu S. and Rizve, Mamshad Nayeem and Shah, Mubarak},
  booktitle={Proceedings of the European Conference on Computer Vision},
  pages={466--483},
  year={2024},
  doi={10.1007/978-3-031-73030-6_26}
}

@inproceedings{CVUSA,
  title={Predicting ground-level scene layout from aerial imagery},
  author={Zhai, Menghua and Bessinger, Zachary and Workman, Scott and Jacobs, Nathan},
  booktitle={Proceedings of the IEEE Conference on Computer Vision and Pattern Recognition},
  pages={867--875},
  year={2017}
}

@inproceedings{CVACT,
  title={Lending orientation to neural networks for cross-view geo-localization},
  author={Liu, Liu and Li, Hongdong},
  booktitle={Proceedings of the IEEE/CVF Conference on Computer Vision and Pattern Recognition},
  pages={5624--5633},
  year={2019}
}

@inproceedings{Tessera,
  title={{TESSERA}: Temporal embeddings of surface spectra for {Earth} representation and analysis},
  author={Feng, Zhengpeng and Atzberger, Clement and Jaffer, Sadiq and Knezevic, Jovana and Sormunen, Silja and Young, Robin and Lisaius, Madeline C and Immitzer, Markus and Jackson, Toby and Ball, James and others},
  booktitle={Proceedings of the IEEE/CVF Conference on Computer Vision and Pattern Recognition},
  pages={34818--34831},
  year={2026}
}

@article{Tesserav2,
  title={{TESSERA} v2: Scaling Pixel-wise {Earth} Foundation Models},
  author={Feng, Zhengpeng and Jaffer, Sadiq and Shokar, Ira and Knezevic, Jovana and Elvers, Mark and Atzberger, Clement and Young, Robin and Naik, Aneesh and Robinson, Niall and Blake, Andrew and others},
  journal={arXiv preprint arXiv:2607.03949},
  year={2026}
}

@article{Alphaearth,
  title={{AlphaEarth} Foundations: An embedding field model for accurate and efficient global mapping from sparse label data},
  author={Brown, Christopher F and Kazmierski, Michal R and Pasquarella, Valerie J and Rucklidge, William J and Samsikova, Masha and Zhang, Chenhui and Shelhamer, Evan and Lahera, Estefania and Wiles, Olivia and Ilyushchenko, Simon and others},
  journal={arXiv preprint arXiv:2507.22291},
  year={2025}
}

@ARTICLE{EarthEmbeddingIntro,
  author={Klemmer, Konstantin and Rolf, Esther and Ru{\ss}wurm, Marc and Camps-Valls, Gustau and Czerkawski, Mikolaj and Ermon, Stefano and Francis, Alistair and Jacobs, Nathan and Kerner, Hannah and Mackey, Lester and Mai, Gengchen and Mac Aodha, Oisin and Reichstein, Markus and Robinson, Caleb and Rolnick, David and Shelhamer, Evan and Sitzmann, Vincent and Tuia, Devis and Zhu, Xiaoxiang},
  journal={IEEE Geoscience and Remote Sensing Magazine}, 
  title={{Earth} Embeddings: Toward artificial intelligence-centric representations of our planet}, 
  year={2026},
  pages={2--15},
  doi={10.1109/MGRS.2026.3710416}}

@article{CityRep,
  title={{CITYREP}: A Unified Benchmark for Urban Representations Across Cities, Tasks, and Modalities},
  author={Liu, Junyuan and Wang, Xinglei and Zeng, Zichao and Feng, Jiazhuang and Qin, Quan and Ilyankou, Ilya and Dong, Guangsheng and Cheng, Tao},
  journal={arXiv preprint arXiv:2605.26036},
  year={2026}
}

@inproceedings{SatCLIP,
  title={{SatCLIP}: Global, General-Purpose Location Embeddings with Satellite Imagery},
  author={Klemmer, Konstantin and Rolf, Esther and Robinson, Caleb and Mackey, Lester and Ru{\ss}wurm, Marc},
  booktitle={Proceedings of the AAAI Conference on Artificial Intelligence},
  volume={39},
  pages={4347--4355},
  year={2025},
  doi={10.1609/aaai.v39i4.32457}
}

@inproceedings{CLIP,
  title={Learning transferable visual models from natural language supervision},
  author={Radford, Alec and Kim, Jong Wook and Hallacy, Chris and Ramesh, Aditya and Goh, Gabriel and Agarwal, Sandhini and Sastry, Girish and Askell, Amanda and Mishkin, Pamela and Clark, Jack and others},
  booktitle={International Conference on Machine Learning},
  pages={8748--8763},
  year={2021},
  organization={PMLR}
}

@article{AETHER,
  title={Beyond {AlphaEarth}: Toward Human-Centered Geospatial Foundation Models via {POI}-Guided Contrastive Learning},
  author={Liu, Junyuan and Qin, Quan and Dong, Guangsheng and Wang, Xinglei and Feng, Jiazhuang and Zeng, Zichao and Cheng, Tao},
  journal={arXiv preprint arXiv:2510.09894v2},
  year={2026},
  url={https://arxiv.org/abs/2510.09894v2}
}

@article{CSR,
  title={Discharge patterns and functional organization of mammalian retina},
  author={Kuffler, Stephen W},
  journal={Journal of Neurophysiology},
  volume={16},
  number={1},
  pages={37--68},
  year={1953}
}

@article{IsoDoG,
  title={Theory of edge detection},
  author={Marr, David and Hildreth, Ellen},
  journal={Proceedings of the Royal Society of London. Series B. Biological Sciences},
  volume={207},
  number={1167},
  pages={187--217},
  year={1980},
  publisher={The Royal Society London}
}

@article{Dinov2,
  title={{DINOv2}: Learning robust visual features without supervision},
  author={Oquab, Maxime and Darcet, Timoth{\'e}e and Moutakanni, Th{\'e}o and Vo, Huy V. and Szafraniec, Marc and Khalidov, Vasil and Fernandez, Pierre and Haziza, Daniel and Massa, Francisco and El-Nouby, Alaaeldin and others},
  journal={Transactions on Machine Learning Research},
  year={2024},
  url={https://openreview.net/forum?id=a68SUt6zFt}
}

@article{Dinov3,
  title={{DINOv3}},
  author={Sim{\'e}oni, Oriane and Vo, Huy V and Seitzer, Maximilian and Baldassarre, Federico and Oquab, Maxime and Jose, Cijo and Khalidov, Vasil and Szafraniec, Marc and Yi, Seungeun and Ramamonjisoa, Micha{\"e}l and others},
    journal = {Transactions on Machine Learning Research},
    year = {2026},
    url = {https://openreview.net/forum?id=2NlGyqNjns},
}

@inproceedings{Convnet,
  title={A {ConvNet} for the 2020s},
  author={Liu, Zhuang and Mao, Hanzi and Wu, Chao-Yuan and Feichtenhofer, Christoph and Darrell, Trevor and Xie, Saining},
  booktitle={Proceedings of the IEEE/CVF Conference on Computer Vision and Pattern Recognition},
  pages={11976--11986},
  year={2022}
}

@inproceedings{ResNet,
  title={Deep residual learning for image recognition},
  author={He, Kaiming and Zhang, Xiangyu and Ren, Shaoqing and Sun, Jian},
  booktitle={Proceedings of the IEEE Conference on Computer Vision and Pattern Recognition},
  pages={770--778},
  year={2016}
}

@inproceedings{MAE,
  title={Masked autoencoders are scalable vision learners},
  author={He, Kaiming and Chen, Xinlei and Xie, Saining and Li, Yanghao and Doll{\'a}r, Piotr and Girshick, Ross},
  booktitle={Proceedings of the IEEE/CVF Conference on Computer Vision and Pattern Recognition},
  pages={16000--16009},
  year={2022}
}

@inproceedings{UniGeoCLIP,
  title = {{UniGeoCLIP}: Unified Geospatial
           Contrastive Learning},
  author = {Astruc, Guillaume and Trulls, Eduard
            and Hosang, Jan and Landrieu, Lo{\"i}c
            and Sarlin, Paul-Edouard},
  booktitle = {EarthVision Workshop, CVPR},
  year = {2026}
}

@article{GAIR,
  title = {{GAIR}: Location-aware self-supervised
           contrastive pre-training with geo-aligned
           implicit representations},
  author = {Liu, Zeping and Lao, Ni and Wang, Zhangyu
            and Jiao, Junfeng and Mai, Gengchen},
  journal = {ISPRS Journal of Photogrammetry
             and Remote Sensing},
  volume = {237},
  pages = {166--182},
  year = {2026},
  doi = {10.1016/j.isprsjprs.2026.04.035}
}

@incollection{FirstLaw,
  title={First law of geography},
  author={Goodchild, M. F.},
  booktitle={International Encyclopedia of Human Geography},
  pages={179--182},
  year={2009},
  publisher={Elsevier Inc.},
  doi={10.1016/B978-008044910-4.00438-7}
}

@article{Scale-Space,
  title={Feature detection with automatic scale selection},
  author={Lindeberg, Tony},
  journal={International Journal of Computer Vision},
  volume={30},
  number={2},
  pages={79--116},
  year={1998},
  publisher={Springer},
  doi={10.1023/A:1008045108935}
}

@article{Calliper,
  title={Multi-modal contrastive learning of urban space representations from {POI} data},
  author={Wang, Xinglei and Cheng, Tao and Law, Stephen and Zeng, Zichao and Yin, Lu and Liu, Junyuan},
  journal={Computers, Environment and Urban Systems},
  volume={120},
  pages={102299},
  year={2025},
  publisher={Elsevier},
  doi={10.1016/j.compenvurbsys.2025.102299}
}

@inproceedings{X2Localizer,
  title={{X$^2$Localizer}: Cross-grained Alignment for Progressive Cross-view Video Geo-localization},
  author={Zeng, Zichao and Fan, Weijia and Chen, Yufan and Goo, June Moh and Zheng, Junwei and Liu, Ruiping and Peng, Kunyu and Zhang, Jiaming and Stiefelhagen, Rainer and Boehm, Jan},
  booktitle = {British Machine Vision Conference (BMVC)},
    year = {2026}, 
    doi = {10.5244/C.40.362},
}

@article{PURE,
  title={Urban Functional Knowledge Transfer through Global Representations amid Uneven Data},
  author={Liu, Junyuan and Wang, Xinglei and Dong, Guangsheng and Sha, Hao and Zeng, Zichao and Deng, Zhicheng and Feng, Jiazhuang and Wang, Xiang and Cheng, Tao},
  journal={arXiv preprint arXiv:2611.01327},
  year={2026},
  url={https://arxiv.org/abs/2611.01327}
}
